\documentclass[10pt,twocolumn,letterpaper]{article}
\usepackage[pagenumbers]{cvpr}
\usepackage[T1]{fontenc}

\usepackage{booktabs}
\usepackage{tabularx}
\usepackage{multirow}
\usepackage{xspace}
\usepackage{pifont}
\usepackage{wasysym}
\usepackage{colortbl}
\usepackage{enumitem}
\usepackage{subcaption}
\usepackage{amsmath,amssymb}
\usepackage{algorithm}
\usepackage{algpseudocode}

\newcommand{\method}{UW-Evolve\xspace}
\newcommand{\harness}{UW-Harness\xspace}
\newcommand{\evolver}{UW-Evolver\xspace}
\newcommand{\uwbench}{UWBench\xspace}
\newcommand{\uvlm}{UVLM\xspace}

\newcommand{\opus}{Opus~5.5\xspace}
\newcommand{\flash}{Gemini~3.8~Flash\xspace}
\newcommand{\gpro}{Gemini~3.1~Pro\xspace}
\newcommand{\sonnet}{Claude~Sonnet~5.5\xspace}

\newcommand{\cmark}{{\color{ForestGreen}\ding{51}}}
\newcommand{\xmark}{{\color{BrickRed}\ding{55}}}
\newcommand{\hmark}{{\color{RoyalBlue}$\LEFTcircle$}}  %

\definecolor{oursrow}{RGB}{232,242,252}
\definecolor{headrow}{RGB}{244,244,244}
\definecolor{boxframe}{RGB}{205,205,205}
\definecolor{boxback}{RGB}{247,247,247}
\newdimen\hdrabove \hdrabove=\aboverulesep
\newif\ifhdropen
\newcommand{\hdrstrut}{\rule[-\dimexpr\arraystretch\dp\strutbox+\hdrabove\relax]{0pt}{\dimexpr\arraystretch\ht\strutbox+\arraystretch\dp\strutbox+\hdrabove+\belowrulesep\relax}}
\newcommand{\hdrclose}{\noalign{\ifhdropen\global\aboverulesep=0pt\global\hdropenfalse\fi}}
\newcommand{\hdr}{\noalign{\global\aboverulesep=\hdrabove\vskip-\belowrulesep\global\hdropentrue}\rowcolor{headrow}\hdrstrut}
\let\hdrOldMid\midrule \let\hdrOldCmid\cmidrule \let\hdrOldTop\toprule
\renewcommand{\toprule}{\noalign{\global\aboverulesep=\hdrabove\global\hdropenfalse}\hdrOldTop}
\renewcommand{\midrule}{\hdrclose\hdrOldMid\noalign{\global\aboverulesep=\hdrabove}}
\renewcommand{\cmidrule}{\hdrclose\hdrOldCmid}
\newcommand{\ours}{\rowcolor{oursrow}}
\newsavebox\subtabbox
\newcommand{\subtab}[2]{\leavevmode\sbox\subtabbox{#2}\vtop{\hbox to\wd\subtabbox{\hss#1\hss}\vskip2pt\nointerlineskip\hbox{\usebox\subtabbox}}}

\usepackage{adjustbox}
\usepackage{tcolorbox}
\tcbuselibrary{skins}
\usepackage{tikz}
\newcommand{\ideaicon}{%
  \tikz[baseline=-0.35ex,x=1em,y=1em,line width=0.65pt,line cap=round,line join=round]{
    \draw[fill=yellow!20] (0.24,0.28) .. controls (0.24,0.43) and (0.08,0.48) .. (0.08,0.66)
      .. controls (0.08,1.06) and (0.72,1.06) .. (0.72,0.66)
      .. controls (0.72,0.48) and (0.56,0.43) .. (0.56,0.28) -- cycle;
    \draw (0.25,0.16) -- (0.55,0.16) (0.3,0.05) -- (0.5,0.05);
    \draw (0.4,1.12) -- (0.4,1.25) (-0.08,0.7) -- (-0.2,0.7)
      (0.88,0.7) -- (1,0.7) (0.02,1.04) -- (-0.07,1.13)
      (0.78,1.04) -- (0.87,1.13);
  }%
}
\newcommand{\fitw}[1]{\adjustbox{max width=\linewidth}{#1}}  %
\makeatletter
\renewcommand\paragraph{\@startsection{paragraph}{4}{\z@}{1.6ex \@plus .3ex \@minus .3ex}{-1em}{\normalfont\normalsize\bfseries}}
\makeatother
\AtBeginDocument{\setlength{\parindent}{1em}\setlength{\parskip}{0pt plus 1pt}}
\newcommand{\tightdisplayskips}{\setlength{\abovedisplayskip}{5pt plus 1pt minus 1.5pt}\setlength{\belowdisplayskip}{5pt plus 1pt minus 1.5pt}\setlength{\abovedisplayshortskip}{3pt plus 1pt minus 1pt}\setlength{\belowdisplayshortskip}{4pt plus 1pt minus 1pt}}
\makeatletter\AtBeginDocument{\g@addto@macro\normalsize{\tightdisplayskips}\tightdisplayskips}\makeatother
\AtBeginDocument{\flushbottom}

\AtBeginDocument{\crefname{figure}{Figure}{Figures}\Crefname{figure}{Figure}{Figures}\crefname{table}{Table}{Tables}\Crefname{table}{Table}{Tables}}

\definecolor{cvprblue}{rgb}{0.21,0.49,0.74}
\usepackage[breaklinks,colorlinks,allcolors=cvprblue]{hyperref}
\hypersetup{pdftitle={UW-Evolve: Failure-Driven Recursive Evolution for Underwater Perception and Control},
  pdfauthor={Chenghao Liu, Haoyu Liu, WenKai Zhang, Yilun Sun, Yuanxiang Wang}}

\title{UW-Evolve: Failure-Driven Recursive Evolution\\for Underwater Perception and Control}
\author{Chenghao~Liu$^{1}$\,\enspace Haoyu~Liu$^{1}$\,\enspace WenKai~Zhang$^{1}$\,\enspace Yilun~Sun$^{1}$\,\enspace Yuanxiang~Wang$^{1}$\\[3pt]
  $^{1}$Tongji University, China}

\begin{document}
\twocolumn[{%
\renewcommand\twocolumn[1][]{#1}%
\maketitle
\begin{center}
\vspace{-1.7em}
\includegraphics[width=0.835\textwidth]{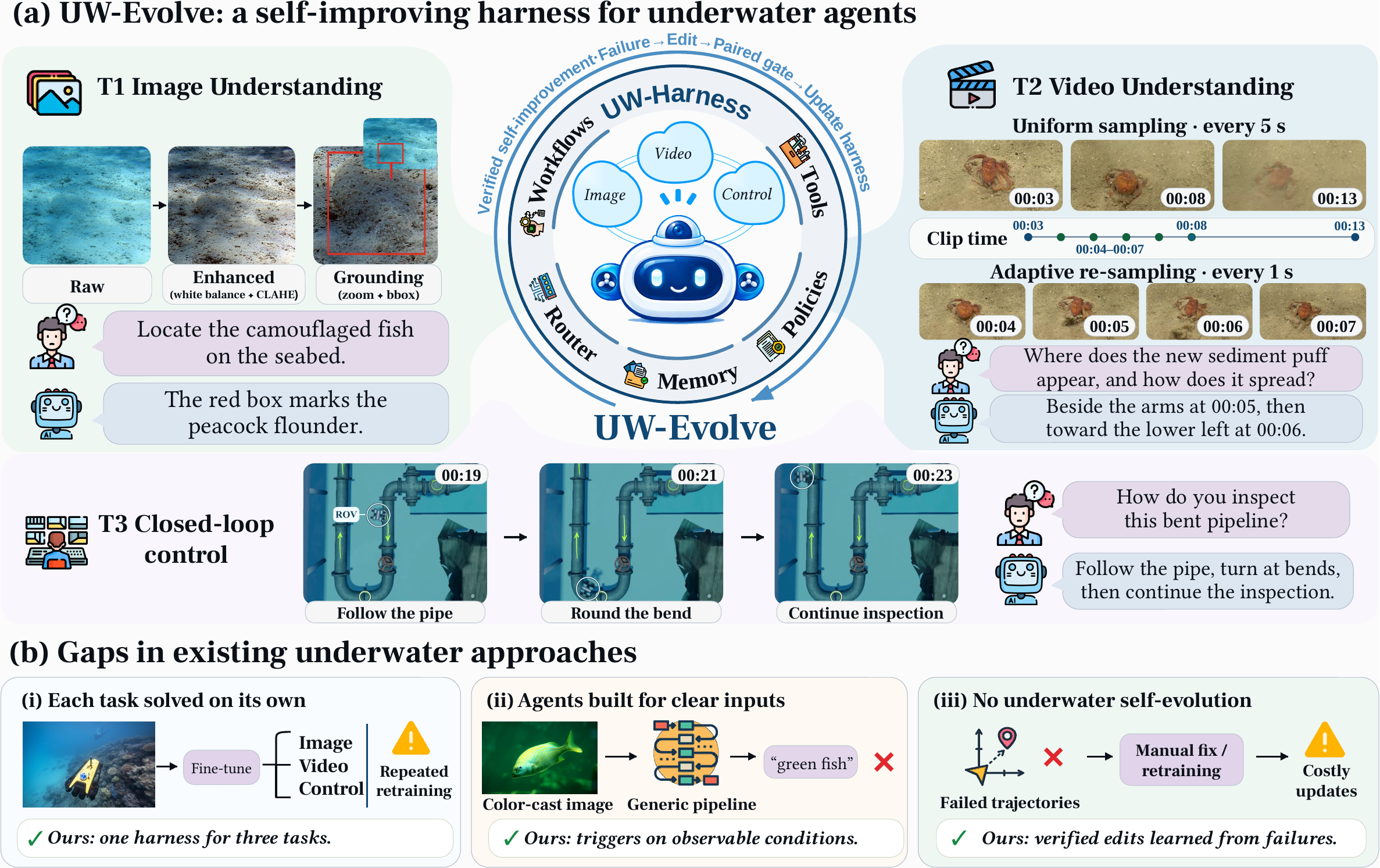}\par
\captionof{figure}{\textbf{Overview of UW-Evolve.} (a) Framework overview. UW-Evolve employs a unified self-improving harness for underwater image understanding, video understanding, and closed-loop control. The harness integrates task-specific workflows, tools, and memory, and iteratively improves through failure-driven evolution with paired validation. (b) Existing underwater approaches rely on task-specific models and perception pipelines designed for clear visual inputs, and lack effective self-evolution from failed trajectories.}
\label{fig:teaser}
\vspace{0.3em}
\end{center}
}]
\begin{abstract}
Vision-language models (VLMs) are evolving from general-purpose visual understanding toward embodied intelligence, enabling agents to perceive, reason, and act in physical environments. However, extending these capabilities to underwater environments remains challenging. Underwater agents require integrated capabilities spanning static scene perception, temporal understanding, and closed-loop decision-making and control, yet existing approaches typically train separate models for individual tasks, lacking a unified framework. Moreover, current agents struggle to adapt to dynamic underwater conditions and rarely leverage costly execution failures for continual improvement. To address these challenges, we introduce UW-Evolve, a unified framework that improves frozen foundation models through verified self-evolution without weight updates. Specifically, we develop UW-Harness, which integrates perception and control tools, workflows, and memory to support image understanding, video understanding, and closed-loop control while adapting agent behavior to underwater conditions. We further propose UW-Evolver, which autonomously refines the harness from execution failures, with verification ensuring reliable improvements. Experiments across these three tasks demonstrate that (i) UW-Evolve improves image and video understanding, surpassing the strongest underwater video understanding baseline by 6.2 points and improving object localization accuracy by 23.1 points; (ii) it increases boat-following success from 10\% to 57.8\%, outperforming the strongest existing self-evolution method by 21.7 points; and (iii) evolved harnesses transfer across model architectures and scales, improving the performance of small open-weight models.
\end{abstract}
\vspace{-0.5em}
\section{Introduction}
\label{sec:intro}

Vision-language models (VLMs) are evolving from general-purpose visual understanding toward embodied AI, enabling agents to perceive, reason, and act in physical environments. Underwater robots are widely used for marine life tracking, coral reef surveys, and pipeline inspection~\cite{usim,uwbench}. These tasks span static scene perception, temporal understanding, and closed-loop control, requiring unified perception, reasoning, and action. Existing approaches mainly follow two directions: \textit{task-specific methods} that separately train models for image understanding, video understanding, and robotic control~\cite{marinegpt,nautilus,uvlm,usim}, and \textit{tool-augmented methods} that enhance frozen foundation models through tools and structured workflows~\cite{zoomeye,videoagent,cavenav,dream}. Despite recent progress, these approaches remain limited in integrating perception, reasoning, and control in complex underwater environments.

Specifically, as illustrated in \cref{fig:teaser}(b), existing approaches face three key limitations. \textit{\textbf{(i) Tasks are solved in isolation.}} Underwater tasks require integrated capabilities spanning image perception, temporal understanding, and closed-loop control. However, existing methods typically train separate models for individual tasks, limiting cross-task integration and increasing the cost of model updates and adaptation. \textit{\textbf{(ii) Limited adaptation to underwater conditions.}} Light attenuation, color distortion, backscatter, and water currents can degrade perception and control, yet existing agents largely rely on fixed tools and workflows that cannot adapt to changing environmental conditions. \textit{\textbf{(iii) Limited learning from costly failures.}} Underwater execution failures often incur substantial trial-and-error and recovery costs, while traditional approaches rely on manual modifications or model retraining. Although recent self-improving agents leverage experience-based reflection~\cite{reflexion} or harness evolution~\cite{metaharness,yang2026guiharvest,zhang2026rsiflow}, they primarily focus on coding and GUI tasks, and insufficiently verified modifications may degrade performance on unseen tasks~\cite{karten2026prime}. These gaps motivate three questions:
\begin{tcolorbox}[enhanced,overlay={\node[fill=boxback,inner sep=1pt] at ([xshift=10pt]frame.north west) {\color{black}\scalebox{1.0}{\ideaicon}};},colback=boxback,colframe=boxframe,boxrule=0.5pt,arc=2pt,left=5pt,right=5pt,top=5pt,bottom=5pt,before skip=8pt,after skip=8pt]
\begin{itemize}[leftmargin=1.1em,itemsep=2pt,topsep=0pt,parsep=0pt,label={$\triangleright$}]
\item \textit{\color{black}Can one agent framework serve underwater image, video, and control tasks?}
\item \textit{\color{black}Can it adapt to underwater degradation rather than assume clear inputs?}
\item \textit{\color{black}Can it learn from its own failed trajectories, cheaply and with verified evidence?}
\end{itemize}
\end{tcolorbox}

To address these challenges, we introduce \textbf{\method}, a unified framework that continuously improves frozen foundation models through verified self-evolution. As shown in \cref{fig:teaser}(a), we develop \textbf{\harness}, which integrates perception and control tools, workflows, policies, and memory to support image understanding, video understanding, and closed-loop control, while adapting agent behavior to observable underwater conditions. Building on this framework, we propose \textbf{UW-Evolver}, which identifies failure patterns from execution trajectories, autonomously refines the harness, and validates improvements through statistical verification. We further enable recursive optimization of \evolver itself, allowing the system to continuously improve without updating foundation model weights. Our main contributions are as follows:
\begin{itemize}[leftmargin=*,itemsep=1pt,topsep=2pt]
\item To our knowledge, \harness is the first underwater agent harness to unify image and video understanding with closed-loop control through shared workflows, and memory while adapting to observable water conditions.
\item We introduce UW-Evolver, which refines the harness from execution failures, verifies edits statistically, and recursively improves its program without weight updates.
\item Experiments on three underwater tasks show that \method outperforms existing baselines and that evolved harnesses transfer across model architectures and scales.
\end{itemize}

\section{Related Work}
\label{sec:related}

\paragraph{Underwater Perception and Robot Autonomy.}
Prior underwater vision-language research primarily trains task-specific domain models. MarineGPT~\cite{marinegpt} and NAUTILUS~\cite{nautilus} instruction-tune multimodal models on marine corpora, AquaticCLIP~\cite{aquaticclip} aligns underwater image-text embeddings, and \uvlm~\cite{uvlm} fine-tunes video LLMs, while \uwbench~\cite{uwbench} shows that frontier models remain brittle on underwater grounding and attributes. For control, USIM~\cite{usim} fine-tunes vision-language-action models in simulation, whereas DREAM~\cite{dream} and CAVE-NAV~\cite{cavenav} prompt VLMs for monitoring and cave navigation. As summarized in \cref{tab:related}, these systems address single task tiers, rely on fixed weights or static prompts, and cannot learn from failures, whereas \method unifies image, video, and closed-loop tasks with one self-evolving harness.

\begin{table}[t]
\centering\caption{\textbf{Capability comparison with prior work.} Frozen: no model weight updates; Tools: perception or control tools; Water: adapts to water conditions; Img., Vid., Ctrl.: image, video, and closed-loop tasks; Evo.: learns from failures; Verif.: tests updates before adoption. \mbox{\cmark: yes}; \mbox{\hmark: partial}; \mbox{\xmark: no}.}
\label{tab:related}
\footnotesize
\setlength{\tabcolsep}{2.9pt}
\fitw{%
\begin{tabular}{@{}l cccccccc@{}}
\toprule
\hdr Method & Frozen & Tools & Water & Img. & Vid. & Ctrl. & Evo. & Verif. \\
\midrule
\rowcolor{headrow}\multicolumn{9}{@{}l@{}}{\textit{Underwater domain models}} \\
MarineGPT~\cite{marinegpt} & \xmark & \xmark & \xmark & \cmark & \xmark & \xmark & \xmark & \xmark \\
NAUTILUS~\cite{nautilus} & \xmark & \xmark & \hmark & \cmark & \xmark & \xmark & \xmark & \xmark \\
UVLM-FT~\cite{uvlm} & \xmark & \xmark & \xmark & \xmark & \cmark & \xmark & \xmark & \xmark \\
\rowcolor{headrow}\multicolumn{9}{@{}l@{}}{\textit{Underwater embodied and autonomy systems}} \\
U0 (VLA)~\cite{usim} & \xmark & \xmark & \xmark & \xmark & \xmark & \cmark & \xmark & \xmark \\
DREAM~\cite{dream} & \cmark & \hmark & \hmark & \xmark & \xmark & \cmark & \xmark & \xmark \\
CAVE-NAV~\cite{cavenav} & \cmark & \xmark & \hmark & \xmark & \xmark & \cmark & \xmark & \xmark \\
\rowcolor{headrow}\multicolumn{9}{@{}l@{}}{\textit{Self-evolving agents}} \\
Reflexion~\cite{reflexion} & \cmark & \xmark & \xmark & \xmark & \xmark & \hmark & \cmark & \xmark \\
ExpeL~\cite{expel} & \cmark & \xmark & \xmark & \xmark & \xmark & \hmark & \cmark & \xmark \\
ADAS~\cite{adas} & \cmark & \hmark & \xmark & \xmark & \xmark & \xmark & \cmark & \hmark \\
\midrule
\ours \method (ours) & \cmark & \cmark & \cmark & \cmark & \cmark & \cmark & \cmark & \cmark \\
\bottomrule
\end{tabular}}
\end{table}

\paragraph{Agentic Perception with Tools.}
Longer reasoning chains can weaken visual grounding and increase hallucinations~\cite{xu2025morethinking}. Liu et al.~\cite{liu2026withinmind} interleave visual and textual reasoning in latent space. Another approach is to use external tools to revisit visual evidence. V*~\cite{vstar} and ZoomEye~\cite{zoomeye} improve image understanding through visual search, DeepEyes~\cite{deepeyes} optimizes tool use via reinforcement learning, VideoAgent and VideoTree~\cite{videoagent,videotree} employ structured workflows for video reasoning, while SayCan and Inner Monologue~\cite{saycan,innermonologue} integrate language planning with robotic skills. In dynamic settings, StreamVibe~\cite{liu2026streamvibe} tracks changing user intent across video frames, while WorldMemArena~\cite{liu2026worldmemarena} tests whether agents update memory as their actions change the environment. Underwater agents also need to adapt how they gather evidence as visibility changes. \method adapts tool use and workflows to underwater degradation and continuously improves its harness through self-evolution.

\paragraph{Self-Improving Agents Evolution.}
Reflexion~\cite{reflexion}, ExpeL~\cite{expel}, and Agent Workflow Memory~\cite{awm} reuse past experience to improve decision-making. ADAS~\cite{adas}, AFlow~\cite{aflow}, and self-referential agents~\cite{godelagent,dgm} improve agent designs by searching over code. Recent work evolves harnesses from execution traces~\cite{metaharness,selfharness,karten2026prime,yang2026guiharvest,pan2026harnesspro,li2026ooharness}, verifies candidate edits through paired comparisons~\cite{harnessbank,evermind2026raven}, evolves the meta-agent~\cite{zhang2026rsiflow,hyperagents,xu2026evo2}, or jointly optimizes harnesses and model weights~\cite{wei2026selfhpo,su2026coevorsi,wang2026harnessrl,ye2026harnesszero}. These studies focus mainly on coding, terminal, or GUI tasks and often select updates on fixed validation sets. Self-Improvement Memory~\cite{yu2026sim} records why harness edits were proposed and how they performed, allowing an optimizer to revisit earlier decisions when the benchmark or policy model changes. \method extends verified harness self-evolution to underwater perception and closed-loop control, learning strategies that adapt to changing water conditions and transfer across model families. To limit overfitting from adaptive data reuse, it verifies edits with re-sampled paired tests, selects the final harness on an independent holdout set, and gates UW-Evolver updates.

\section{Method}
\label{sec:method}

\begin{figure*}[t]
\centering
\includegraphics[width=\linewidth]{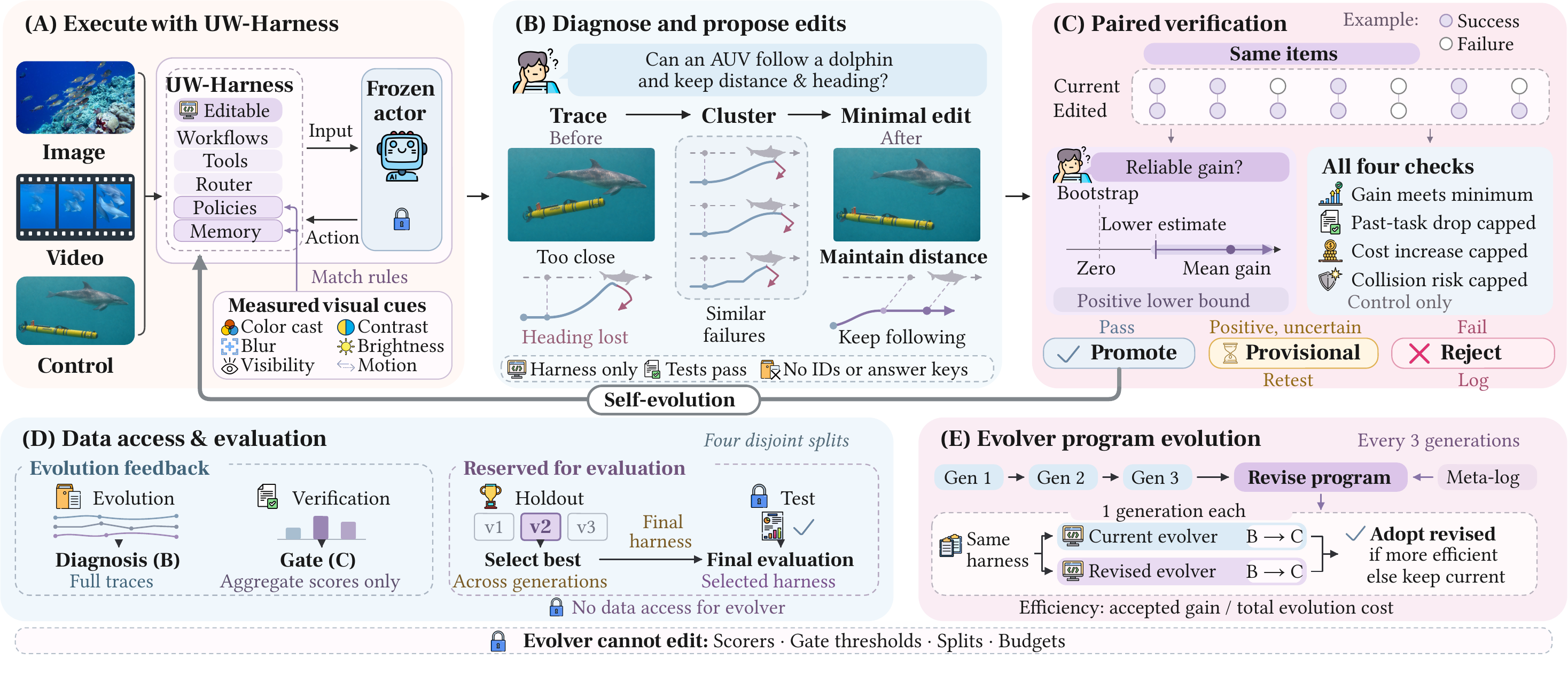}
\caption{\textbf{Overview of \method.} (a) \harness wraps a frozen actor with editable workflows, tools, policies, memory, and a task router, and triggers policies and memory rules from measured visual cues such as color cast, contrast, and blur. (b) \evolver diagnoses execution traces, clusters similar failures, and proposes minimal edits that touch only the harness. (c) Each edit is compared with the current harness on the same items and is promoted only if its gain has a positive bootstrap lower bound and passes all four checks; uncertain edits are retested, and rejected ones are logged. (d) Evolution uses full traces on $\mathcal{D}_\text{evo}$ and only aggregate scores on $\mathcal{D}_\text{sel}$, while the final harness is selected on $\mathcal{D}_\text{hold}$ and evaluated once on $\mathcal{D}_\text{test}$, both hidden from \evolver. (e) Every three generations, \evolver revises its own program and adopts the revision only if it yields more accepted gain per unit of evolution cost.}
\label{fig:method}
\end{figure*}

\subsection{Problem Formulation}
\label{sec:method:formulation}

Let $\pi$ be a frozen foundation model, termed the \emph{actor}, and let $H$ be a \emph{harness} comprising the code, prompts, and memory that determine what $\pi$ observes, which tools it may invoke, and how its outputs translate into answers or actions. Executing $\pi$ within $H$ on an instance $x$ produces a trajectory $\tau=\textsc{Run}(\pi,H,x)$ with a task score $s(\tau)\in[0,1]$, a monetary cost $c(\tau)$, and, in closed-loop settings, a collision indicator $\kappa(\tau)\in\{0,1\}$. Over a task distribution $\mathcal{D}$, the expected score, cost, and collision rate are defined as
\begin{equation}
J(H),\,C(H),\,K(H)=\mathbb{E}_{x\sim\mathcal{D}}\big[s(\tau),\,c(\tau),\,\kappa(\tau)\big].
\label{eq:objectives}
\end{equation}
Starting from a manually designed harness $H_0$, we optimize
\begin{equation}
\max_{H\in\mathcal{H}}\,J(H)\quad\text{s.t.}\quad C(H)\le B,\;\; K(H)\le K(H_0),
\label{eq:problem}
\end{equation}
where $\mathcal{H}$ denotes the set of harnesses reachable from $H_0$ via admissible edits and $B$ is a per-instance budget. The weights of $\pi$ remain fixed throughout. This search is guided by \evolver $\mathcal{E}$, a second frozen model that executes a \emph{\evolver program} $E_j$.

\paragraph{Task Tiers and Data Protocol.}
\label{sec:method:tiers}
We instantiate $\mathcal{D}$ across three tiers of increasing interaction complexity, progressing from static perception to temporal understanding and closed-loop control.
In \textit{\textbf{T1 (Image Understanding)}}, the actor answers questions about underwater images or localizes referred objects using bounding boxes.
In \textit{\textbf{T2 (Video Understanding)}}, the actor performs temporal reasoning through multiple-choice questions about underwater videos.
In \textit{\textbf{T3 (Closed-loop Control)}}, the actor plans over a frozen vision-language-action executor.
Every $h$ seconds, it observes the current frame, recent history, and proprioceptive state, then issues a subgoal to the executor, invokes a harness skill, or terminates the task.
Episode success is determined by the simulator's built-in checker.
Each tier is partitioned into four disjoint splits:
$\mathcal{D}_{\text{evo}}$ for failure analysis using full execution traces,
$\mathcal{D}_{\text{sel}}$ for candidate verification using aggregate scores,
$\mathcal{D}_{\text{hold}}$ for final harness selection without evolver access,
and $\mathcal{D}_{\text{test}}$ for one-time final evaluation.

\subsection{\harness}
\label{sec:method:harness}

\paragraph{Unified Harness Architecture.}
As shown in \cref{fig:method}(a), \harness is a five-tuple $H=(W,T,P,M,R)$, where $W$, $T$, $P$, $M$, and $R$ denote workflows, tools, triggered policies, scoped memory, and a task router, respectively. The router $R$ selects the workflow corresponding to each task type, while the remaining components jointly manage the actor's observations, tool calls, and execution. All components are implemented as editable, version-controlled code and text, whereas actor adapters, scorers, data splits, and verification thresholds form a read-only \emph{protected} set. Through a unified model-calling interface and normalized image coordinates, the same harness applies directly to different frozen foundation models.

\paragraph{Underwater Condition Representation.}
To adapt to underwater environments, \harness uses observable condition features $\phi(x)$ as the basis for policy triggering and tool selection. Given an image $x$ with mean RGB channel intensities $\mu_R,\mu_G,\mu_B$, the condition features are
\begin{equation}
\phi(x)=(\rho,\sigma,\beta,\ell),\qquad \rho=\frac{\mu_R}{\mu_G},
\label{eq:phi}
\end{equation}
where $\rho$ is the red-to-green intensity ratio reflecting red-light attenuation, $\sigma$ is the RMS contrast measuring contrast degradation, $\beta$ is the variance of the Laplacian characterizing blur, and $\ell$ is the mean luminance. For video and closed-loop tasks, the features further include cross-frame target visibility and lateral image motion to capture target changes and motion drift. These measurable features provide a unified representation of the environment state for the subsequent conditional policies.

\paragraph{Tools and Task Workflows.}
The tool set $T$ contains deterministic operations for different tasks. For image understanding, it provides white balance, contrast equalization, dehazing, local crop-and-zoom, and grid tiling. For video understanding, it provides uniform, range, and keyframe sampling. For closed-loop control, it provides the control skills \emph{re-observe}, \emph{back-off}, \emph{slow-approach}, and \emph{hover}, whose entry, exit, and timeout conditions are enforced by the runner. Each workflow $w\in W$ is defined as a bounded loop of observation, tool invocation, reasoning, and self-checking that produces a final answer or control action. For object localization, the harness combines coarse localization, local zoom-in, and coordinate back-mapping to refine the bounding-box prediction. For video tasks, the system first samples frames uniformly and then densely re-samples the corresponding time interval whenever target visibility changes between adjacent sampled frames.

\paragraph{Condition-Triggered Policies and Scoped Memory.}
To dynamically adjust execution according to task requirements and environmental conditions, a triggered policy is defined as $p=(c_p,a_p)\in P$, where $c_p$ is a verifiable trigger over the condition features $\phi(x)$ and the task type $q$, and $a_p$ is the corresponding instruction or tool call. A policy is activated only when $c_p(\phi(x),q)=1$. For example, the system triggers the corresponding image enhancement only when image contrast or luminance falls below a preset threshold.

A memory rule $m=(c_m,a_m,\mathcal{S}_m,\mathcal{N}_m,e_m)$ extends a policy, whose trigger $c_m$ and action $a_m$ are defined as above, with an applicability scope $\mathcal{S}_m$, a set of counterexamples $\mathcal{N}_m$, and the evidence $e_m$ of the performance gain obtained when the rule passed paired verification. Among the memory rules whose triggers are satisfied, the system adds the $r$ highest-scoring rules to the model context according to
\begin{equation}
\mathrm{score}(m\,|\,x)=\mathbb{I}[x\in\mathcal{S}_m]\,\big(\mathrm{LCB}(e_m)-\lambda\,|\mathcal{N}_m|\big),
\label{eq:retrieval}
\end{equation}
where $\mathrm{LCB}$ denotes a lower confidence bound and $\lambda$ controls the counterexample penalty. By jointly accounting for a rule's applicability scope, verification evidence, and past counterexamples, this mechanism reduces the chance of retrieving rules that lack reliable evidence. In addition, a leakage filter excludes rules that contain task identifiers or ground-truth answers.

\begin{algorithm}[t]
\caption{\method}
\label{alg:evolve}
\small
\begin{algorithmic}[1]
\Require actor $\pi$, evolver $\mathcal{E}$, $H_0$, $E_0$, splits $\mathcal{D}_\text{evo},\mathcal{D}_\text{sel},\mathcal{D}_\text{hold}$
\State $H^\star\gets H_0$, $j\gets 0$
\For{$k=0,1,\dots,k_\text{max}-1$}
  \State $\mathcal{T}\gets\textsc{Rollout}(\pi,H_k,\mathcal{D}_\text{evo})$
  \State $\{F_\ell\}\gets\mathcal{E}.\textsc{Diagnose}(\mathcal{T};E_j)$
  \State $\{\Delta\}\gets\mathcal{E}.\textsc{Propose}(\{F_\ell\},H_k,\text{negatives};E_j)$
  \State $S_k\gets$ fresh subset of $\mathcal{D}_\text{sel}$
  \State $\mathcal{A}_k\gets\{\Delta: G(\Delta;H_k,S_k)=1\}$ \Comment{Eq.~\eqref{eq:gate}}
  \State $H_{k+1}\gets\textsc{MergeAndReverify}(H_k,\mathcal{A}_k)$
  \If{$\hat J_\text{hold}(H_{k+1})>\hat J_\text{hold}(H^\star)$}
    \State $H^\star\gets H_{k+1}$ \Comment{Eq.~\eqref{eq:select}}
  \EndIf
  \If{$(k+1) \bmod k_\text{meta}=0$}
    \State $E_{j+1}\gets\mathcal{E}.\textsc{MetaPropose}(\text{meta-log})$
    \State \textbf{if} $\eta(E_{j+1})>\eta(E_j)$ \textbf{then} $j\gets j+1$ \Comment{Eq.~\eqref{eq:eta}}
  \EndIf
\EndFor
\State \Return $H^\star$ \Comment{evaluated once on $\mathcal{D}_\text{test}$}
\end{algorithmic}
\end{algorithm}

\subsection{Failure-Driven Self-Evolution}
\label{sec:method:evolution}

As shown in \cref{fig:method}(b--d) and \cref{alg:evolve}, \method achieves continual self-evolution by iterating failure analysis, harness editing, and performance evaluation. Each generation derives candidate edits from past execution traces, keeps only updates with reliable performance gains, and selects the final harness on an independent holdout set. \evolver further optimizes itself recursively to continually improve its evolution strategy.

\paragraph{Failure-Guided Harness Refinement.}
In generation $k$, the current harness $H_k$ is executed on $\mathcal{D}_\text{evo}$, and full traces are recorded, including tool calls, intermediate observations, and outcomes. \evolver clusters the failed traces by task type, water condition features $\phi$, and error category, and contrasts them with successful cases to form failure clusters $\{F_\ell\}$. For each cluster, \evolver proposes up to three improvement hypotheses and generates a corresponding candidate edit $\Delta$ for each. Each edit modifies a single harness component, so that its effect is attributable and easy to revert. Edits that touch the protected set, fail unit tests, or violate the leakage constraints are rejected, and their failure reasons are stored in a \emph{negative library} to avoid re-proposing ineffective edits.

\paragraph{Statistical Evaluation of Candidate Updates.}
\label{sec:method:gate}
To evaluate a candidate edit, a verification subset $S_k$ of $n$ items is re-sampled from $\mathcal{D}_\text{sel}$ in every generation, and the current harness $H_k$ is compared with the edited harness $H_k\oplus\Delta$ on the same items. The paired score differences are
\begin{equation}
d_i=s\big(\tau_i^{H_k\oplus\Delta}\big)-s\big(\tau_i^{H_k}\big),\qquad \displaystyle \bar d=\frac{1}{n}\sum\limits_{i\in S_k}d_i .
\label{eq:paired}
\end{equation}
Pairing reduces the variance introduced by differences in item difficulty. A one-sided lower confidence bound $\mathrm{LCB}_\alpha(\bar d)$ on the mean gain is estimated via bootstrap, and the acceptance criterion is
\begin{equation}
G(\Delta)=\mathbb{I}[\bar d\ge\delta]\cdot\mathbb{I}[\mathrm{LCB}_\alpha(\bar d)>0]\cdot\mathbb{I}[\Delta\in\mathcal{S}(H_k)].
\label{eq:gate}
\end{equation}
A candidate edit is accepted only if $G(\Delta)=1$. Here, $\delta$ is the minimum gain threshold, and $\mathcal{S}(H_k)$ is the set of edits that satisfy the constraints: the performance drop on a fixed regression set is at most $\epsilon_\mathcal{R}$, the execution cost increases by at most $\gamma$, and the collision rate does not increase in closed-loop control. An edit with a positive gain but insufficient statistical evidence is re-evaluated on fresh items in the next generation. All accepted edits are merged and verified jointly to form the next-generation harness $H_{k+1}$.

\paragraph{Holdout-Based Harness Selection.}
\label{sec:method:selection}
To reduce the bias from adaptive data reuse across many rounds of candidate evaluation, $S_k$ is re-sampled in every generation, which prevents overfitting to a fixed set of verification items. In addition, the final harness is selected on an independent holdout set $\mathcal{D}_\text{hold}$ that \evolver cannot access:
\begin{equation}
H^\star=H_{k^\star},\quad k^\star=\arg\max\limits_{0\le k\le k_\text{max}}\hat J_\text{hold}(H_k),
\label{eq:select}
\end{equation}
where $\hat J_\text{hold}$ denotes the empirical performance of a harness on the holdout set. The selected $H^\star$ is evaluated only once on the test set $\mathcal{D}_\text{test}$.

\providecommand{\mlogo}[1]{\makebox[1.25em][l]{\raisebox{-0.16em}{\includegraphics[height=0.92em]{fig/logo/#1.png}}}}
\providecommand{\mnone}{\makebox[1.25em][l]{}}
\begin{table*}[t]
\centering
\caption{Comparison with state-of-the-art methods across three underwater tasks. (a) Image understanding: VQA accuracy, referring accuracy (Acc@0.5), and mIoU. (b) Video understanding: multiple-choice accuracy (MCA). (c) Closed-loop control: navigation and boat-following success rates (SR). Comparisons include foundation models, domain-specific models, and frozen-actor baselines.}
\label{tab:sota}
\footnotesize
\def\gA{1.0pt}\def\gC{3.857pt}%
\setlength{\tabcolsep}{5.2pt}
{\renewcommand{\arraystretch}{0.95}\setlength{\tabcolsep}{3.6pt}%
\begin{tabular}[t]{@{}l ccc@{}}
\multicolumn{4}{c}{\textbf{(a) T1: Image Understanding}}\\[1pt]
\toprule
\hdr Method & VQA & Acc@0.5 & mIoU \\
\midrule
\rowcolor{headrow}\multicolumn{4}{@{}l@{}}{\textit{Proprietary models (zero-shot)}} \\[\gA]
\mlogo{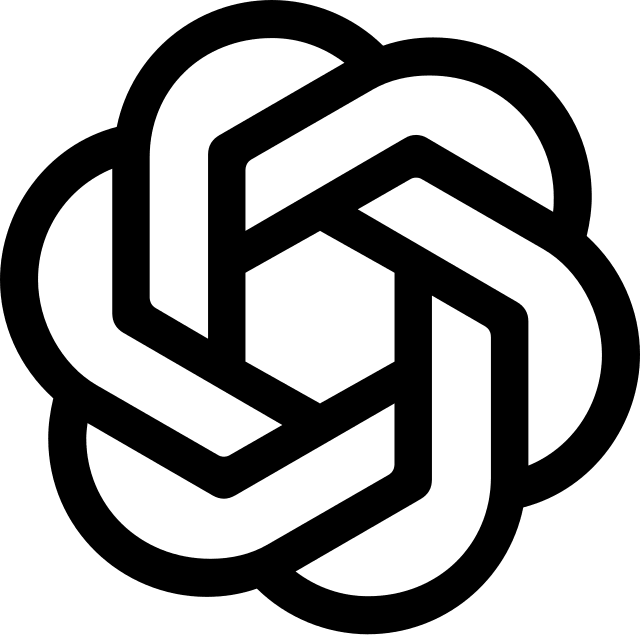}GPT-5~\cite{gpt5}  & 93.44 & 62.81 & 54.22 \\[\gA]
\mlogo{openai}GPT-5-mini~\cite{gpt5}         & 89.50 & 70.37 & 56.20 \\[\gA]
\mlogo{openai}GPT-4o~\cite{gpt4o}             & 90.95 & 28.29 & 36.78 \\[\gA]
\mlogo{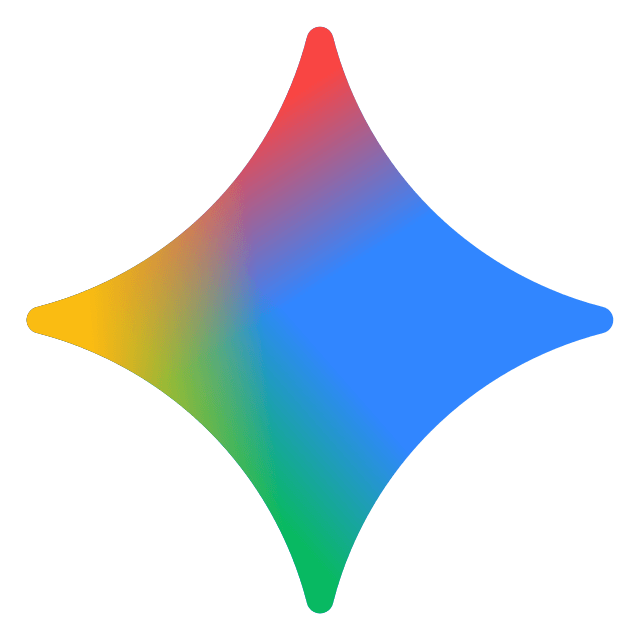}Gemini-2.5-Flash~\cite{gemini25}   & 37.12 & 60.21 & 52.97 \\[\gA]
\rowcolor{headrow}\multicolumn{4}{@{}l@{}}{\textit{Open-source models (zero-shot)}} \\[\gA]
\mlogo{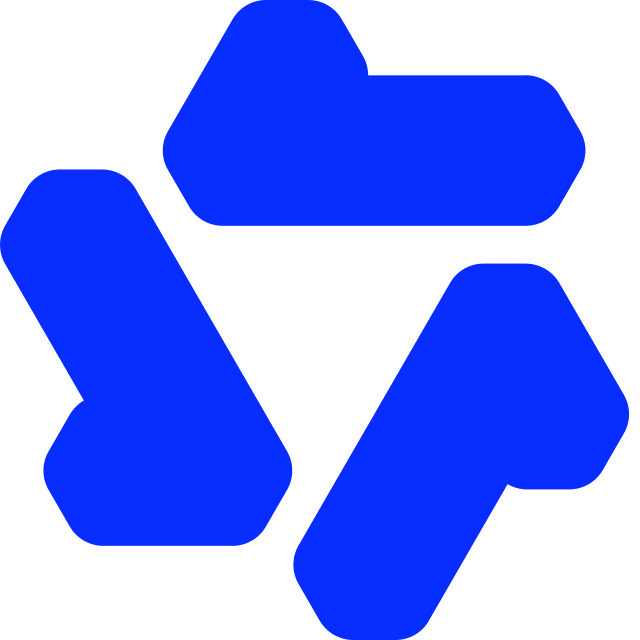}Qwen2.5-VL-7B~\cite{qwen25vl}   & 39.06 & 37.15 & 32.77 \\[\gA]
\mlogo{qwen}Qwen2.5-VL-72B~\cite{qwen25vl}  & 91.04 & 90.90 & 77.90 \\[\gA]
\mlogo{qwen}Qwen3-VL-30B~\cite{qwen3vl}     & 91.66 & 94.40 & 80.18 \\[\gA]
\mlogo{qwen}Qwen3-VL-30B-Thinking~\cite{qwen3vl} & 41.39 & 56.52 & 50.78 \\[\gA]
\rowcolor{headrow}\multicolumn{4}{@{}l@{}}{\textit{Frozen actor and UW-Evolve (ours)}} \\[\gA]
\mlogo{gemini}\flash~\cite{geminiflash38}            & 91.56 & 74.33 & 73.16 \\[\gA]
\ours \mnone + \method       & 94.69 & 97.39 & \textbf{92.34} \\[\gA]
\mlogo{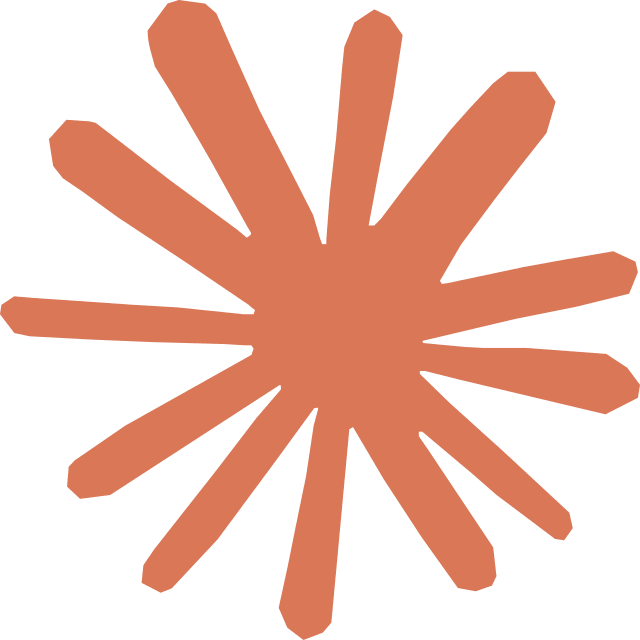}\sonnet~\cite{claudesonnet55}            & 94.11 & \textbf{97.56} & 91.67 \\[\gA]
\ours \mnone + \method       & 94.66 & 97.28 & 91.46 \\[\gA]
\mlogo{gemini}\gpro~\cite{geminipro31}            & 92.94 & 81.33 & 76.49 \\[\gA]
\ours \mnone + \method       & 94.83 & 97.44 & 91.07 \\[\gA]
\mlogo{qwen}Qwen3.8-27B~\cite{qwen38}   & 92.50 & 70.78 & 61.39 \\[\gA]
\ours \mnone + \method       & \textbf{95.72} & \textbf{97.56} & 91.04 \\
\bottomrule
\end{tabular}}\hfill
{\renewcommand{\arraystretch}{0.95}\setlength{\tabcolsep}{5pt}%
\begin{tabular}[t]{@{}l c@{}}
\multicolumn{2}{c}{\textbf{(b) T2: Video Understanding}}\\[1pt]
\toprule
\hdr Method & MCA \\
\midrule
\rowcolor{headrow}\multicolumn{2}{@{}l@{}}{\textit{Proprietary models (zero-shot)}} \\
\mlogo{openai}GPT-4o~\cite{gpt4o}              & 77.72 \\
\mlogo{claude}Claude-3.7-Sonnet~\cite{claude37}   & 76.61 \\
\mlogo{gemini}Gemini-2.5-Flash~\cite{gemini25}    & 78.22 \\
\rowcolor{headrow}\multicolumn{2}{@{}l@{}}{\textit{Open-source models (zero-shot)}} \\
\mlogo{qwen}Qwen2.5-VL-72B~\cite{qwen25vl} & 75.97 \\
\mlogo{qwen}Qwen2.5-VL-7B~\cite{qwen25vl}  & 66.22 \\
\mlogo{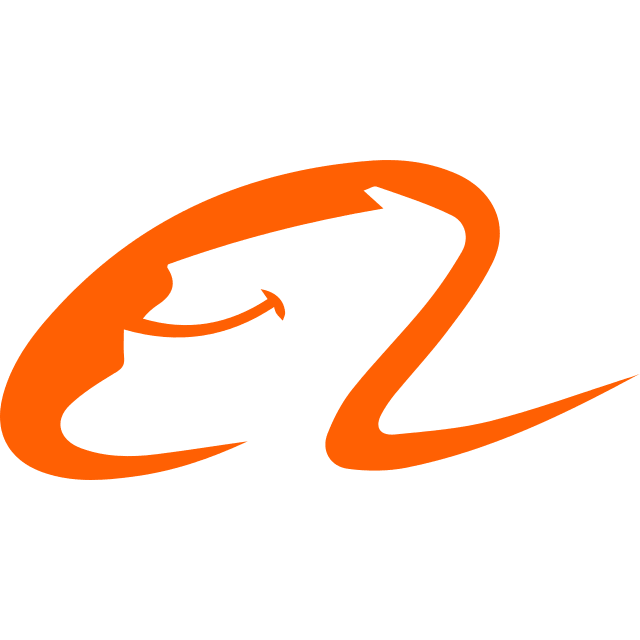}VideoLLaMA3-7B~\cite{videollama3}      & 63.83 \\
\rowcolor{headrow}\multicolumn{2}{@{}l@{}}{\textit{Fine-tuned underwater video models}} \\
\mlogo{qwen}Qwen2.5-VL-7B~\cite{qwen25vl}  & 71.69 \\
\mlogo{alibaba}VideoLLaMA3-7B~\cite{videollama3} & 76.85 \\
\mlogo{alibaba}VideoLLaMA3-2B~\cite{videollama3} & 70.41 \\
\rowcolor{headrow}\multicolumn{2}{@{}l@{}}{\textit{Frozen actor and UW-Evolve (ours)}} \\
\mlogo{gemini}\flash~\cite{geminiflash38}            & 78.32 \\
\ours \mnone + \method       & 82.39 \\
\mlogo{claude}\sonnet~\cite{claudesonnet55}            & 81.38 \\
\ours \mnone + \method       & \textbf{84.44} \\
\mlogo{gemini}\gpro~\cite{geminipro31}            & 80.44 \\
\ours \mnone + \method       & 82.51 \\
\mlogo{qwen}Qwen3.8-27B~\cite{qwen38}   & 71.77 \\
\ours \mnone + \method       & 82.99 \\
\bottomrule
\end{tabular}}\hfill
{\renewcommand{\arraystretch}{0.95}\setlength{\tabcolsep}{3.6pt}%
\begin{tabular}[t]{@{}l cc@{}}
\multicolumn{3}{c}{\textbf{(c) T3: Closed-loop Control}}\\[1pt]
\toprule
\hdr Method & Nav.\ SR & Track SR \\
\midrule
\rowcolor{headrow}\multicolumn{3}{@{}l@{}}{\textit{VLAs fine-tuned on USIM}} \\[\gC]
\mnone OpenVLA~\cite{openvla}   & 25.6 & 5.0  \\[\gC]
\mlogo{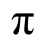}$\pi_{0.5}$~\cite{pi05}  & 46.9 & 10.0 \\[\gC]
\mlogo{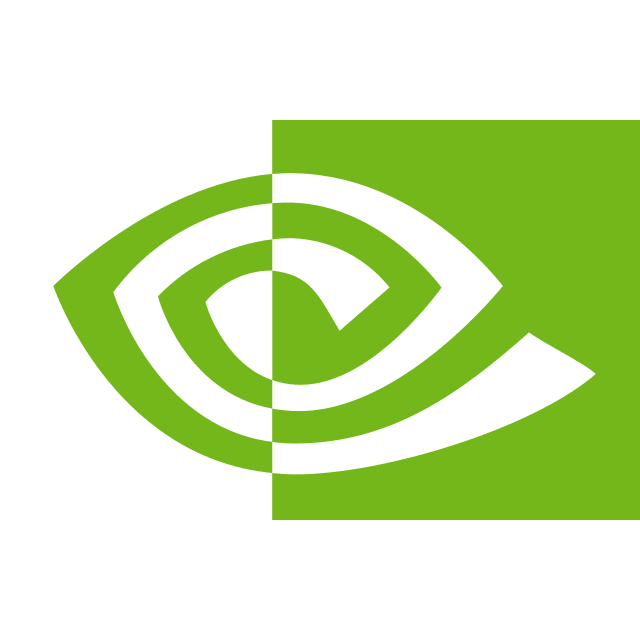}GR00T N1.5~\cite{gr00t15}  & 76.3 & 30.0 \\[\gC]
\mnone U0~\cite{usim}  & 87.5 & 40.0 \\[\gC]
\rowcolor{headrow}\multicolumn{3}{@{}l@{}}{\textit{Frozen planner over U0}} \\[\gC]
\mnone U0~\cite{usim} alone & 91.7 & 0.0 \\[\gC]
\mlogo{claude}\sonnet~\cite{claudesonnet55} & 95.0 & 10.0 \\[\gC]
\mnone + $H_0$ & 93.3 & 10.0 \\[\gC]
\mnone + hand-written follow & 95.0 & 56.4 \\[\gC]
\ours \mnone + \method & 93.3 & \textbf{58.3}{\scriptsize$\pm$14.9} \\[\gC]
\mlogo{gemini}\flash~\cite{geminiflash38} & 96.7 & 10.0 \\[\gC]
\mnone + $H_0$ & 95.0 & 23.3 \\[\gC]
\mnone + hand-written follow & 95.0 & 46.7 \\[\gC]
\ours \mnone + \method & \textbf{97.0} & \textbf{57.8}{\scriptsize$\pm$15.8} \\
\bottomrule
\end{tabular}}
\end{table*}
\begin{table*}[t]
\centering
\caption{Comparison with self-evolution methods on the sealed test sets. All methods share the same initial harness, tools, \evolver, data, and compute budget. Results are mean $\pm$ std over two seeds for T1 and T2 and three seeds for T3.}
\label{tab:main}
\footnotesize
\setlength{\tabcolsep}{1.7pt}
\renewcommand{\arraystretch}{0.95}
\begin{tabular}{@{}l ccccc ccccc@{}}
\toprule
\hdr & \multicolumn{5}{c}{\mlogo{claude}\sonnet} & \multicolumn{5}{c}{\mlogo{gemini}\flash} \\
 \cmidrule(lr){2-6}\cmidrule(l){7-11}
\hdr Method & T1 VQA & T1 Acc@0.5 & T1 mIoU & T2 MCA & T3 Track & T1 VQA & T1 Acc@0.5 & T1 mIoU & T2 MCA & T3 Track \\
\midrule
Raw (no harness) & 94.11 & 97.56 & 91.67 & 81.38 & 10.0 & 91.56 & 74.33 & 73.16 & 78.32 & 8.3 \\
$H_0$ (hand-written) & 94.61 & 97.33 & 91.42 & 82.74 & 10.0 & 94.00 & 96.89 & 91.90 & 79.50 & 8.3 \\
\midrule
+ Reflexion-style~\cite{reflexion} & 94.63{\scriptsize$\pm$0.20} & 97.44{\scriptsize$\pm$0.12} & 91.48{\scriptsize$\pm$0.05} & 83.00{\scriptsize$\pm$0.77} & 36.1{\scriptsize$\pm$2.1} & 94.97 {\scriptsize$\pm$0.25} & 97.62 {\scriptsize$\pm$0.05} & 92.42 {\scriptsize$\pm$0.03} & 79.34{\scriptsize$\pm$0.85} & 30.0{\scriptsize$\pm$2.9} \\
+ ExpeL-style~\cite{expel} & 94.78 {\scriptsize$\pm$0.22} & 97.78{\scriptsize$\pm$0.45} & 91.63{\scriptsize$\pm$0.09} & 83.97{\scriptsize$\pm$0.64} & 33.3{\scriptsize$\pm$20.0} & 94.72{\scriptsize$\pm$0.39} & 97.50{\scriptsize$\pm$0.06} & 92.33{\scriptsize$\pm$0.17} & 78.70{\scriptsize$\pm$0.89} & 27.8{\scriptsize$\pm$16.7} \\
+ ADAS-style~\cite{adas} & 94.50{\scriptsize$\pm$0.06} & 97.56{\scriptsize$\pm$0.12} & 91.55{\scriptsize$\pm$0.03} & 83.59{\scriptsize$\pm$0.93} & 12.2{\scriptsize$\pm$3.1} & 93.91{\scriptsize$\pm$0.09} & 97.44{\scriptsize$\pm$0.00} & 92.22{\scriptsize$\pm$0.07} & 81.62{\scriptsize$\pm$0.27} & 10.0{\scriptsize$\pm$1.7} \\
\midrule
+ random legal edits (gated) & 94.62{\scriptsize$\pm$0.05} & 97.38{\scriptsize$\pm$0.05} & 91.44{\scriptsize$\pm$0.04} & 82.74{\scriptsize$\pm$0.00} & 12.8{\scriptsize$\pm$3.9} & 94.09{\scriptsize$\pm$0.30} & 97.22{\scriptsize$\pm$0.00} & 92.15{\scriptsize$\pm$0.04} & 79.50{\scriptsize$\pm$0.00} & 11.1{\scriptsize$\pm$2.9} \\
+ \method w/o gate & 94.28{\scriptsize$\pm$0.00} & 97.38{\scriptsize$\pm$0.05} & 91.45{\scriptsize$\pm$0.03} & 83.33{\scriptsize$\pm$0.51} & 45.0{\scriptsize$\pm$21.2} & 93.67{\scriptsize$\pm$0.50} & 97.62 {\scriptsize$\pm$0.16} & 92.22{\scriptsize$\pm$0.16} & 80.86{\scriptsize$\pm$0.35} & 38.9{\scriptsize$\pm$15.7} \\
\ours + \method (ours) & \textbf{94.89}{\scriptsize$\pm$0.05} & \textbf{98.28} {\scriptsize$\pm$0.05} & \textbf{92.46}{\scriptsize$\pm$0.01} & \textbf{84.44}{\scriptsize$\pm$0.25} & \textbf{57.8}{\scriptsize$\pm$14.9} & \textbf{95.60}{\scriptsize$\pm$0.15} & \textbf{98.80}{\scriptsize$\pm$0.17} & \textbf{94.44}{\scriptsize$\pm$0.18} & \textbf{82.39}{\scriptsize$\pm$0.09} & \textbf{52.2}{\scriptsize$\pm$11.7} \\
\bottomrule
\end{tabular}
\end{table*}
\paragraph{Recursive Evolver Optimization.}
\label{sec:method:recursive}
Beyond optimizing the harness, \evolver recursively updates its own improvement strategy. The \evolver program $E_j$ comprises failure clustering, hypothesis generation, code-edit templates, and the trace-sampling strategy. Its efficiency is measured by the effective performance gain per unit of evolution cost:
\begin{equation}
\eta(E)=\frac{1}{C_\text{evo}(E)}\sum_{\Delta\in\mathcal{A}(E)}\bar d_\Delta,
\label{eq:eta}
\end{equation}
where $\mathcal{A}(E)$ is the set of edits accepted by program $E$ in one generation and $C_\text{evo}(E)$ is the corresponding evolution cost. Every $k_\text{meta}$ generations, \evolver generates a candidate program $E_{j+1}$ from the history of edits, evaluation outcomes, and cost records. A \emph{meta-gate} then runs the old and new programs from the same harness state and adopts the updated program only if $\eta(E_{j+1})>\eta(E_j)$. Because scorers, evaluation thresholds, data splits, and budgets lie outside the editable scope, \evolver cannot raise its own score by relaxing the evaluation constraints, which yields constrained recursive self-evolution.

\section{Experiments}
\label{sec:exp}

In this section, we conduct experiments to answer the following research questions:
\begin{itemize}[leftmargin=1.1em,nosep,label={\ding{168}}]
\item \textbf{RQ1:} Does \method outperform foundation, fine-tuned underwater, and self-evolution baselines?
\item \textbf{RQ2:} Which components drive the gain, and does it persist under stronger underwater degradation?
\item \textbf{RQ3:} Do evolved harnesses transfer across model families and to small open-weight actors?
\item \textbf{RQ4:} What do the committed edits look like, and what underwater task knowledge do they encode?
\end{itemize}

\begin{figure*}[t]
\centering
\includegraphics[width=\linewidth]{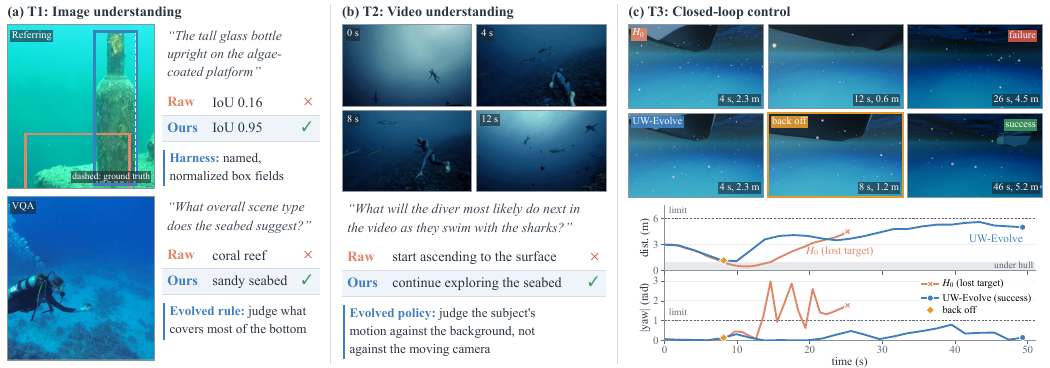}
\caption{\textbf{Qualitative examples across the three task tiers.} We show the outputs of the initial harness and \method on underwater image understanding (T1), video understanding (T2), and closed-loop control (T3), with the responsible harness component. On T1 and T2, bounding-box normalization and refined scene-judgment and motion-reasoning strategies improve accuracy. On T3, the evolved back-off rule (amber frame) keeps distance and heading errors within the evaluation limits, whereas $H_0$ loses the target.}
\label{fig:examples}
\end{figure*}
\subsection{Setup}
\label{sec:exp:setup}

\paragraph{Benchmarks.} We evaluate \method on three task tiers. For T1, we use UWBench~\cite{uwbench} and report VQA accuracy, referring accuracy (Acc@0.5), and mean Intersection over Union (mIoU). For T2, we use UVLM~\cite{uvlm} and report multiple-choice accuracy (MCA). For T3, we evaluate navigation and boat-following tasks in U0env~\cite{usim}, reporting success rates determined by the official evaluator. Evolution uses only fixed subsets of the training data, while final evaluation is conducted on pre-defined sealed test sets comprising 600 VQA samples, 300 referring samples, 392 video questions, and 60 episodes per T3 task under unseen configurations. All evaluations follow the official input and scoring protocols.

\paragraph{Baselines.}
We set up three groups of baselines for a systematic comparison. (i) \emph{Existing models}: public foundation models, fine-tuned video understanding models, and vision-language-action (VLA) models trained on USIM~\cite{uwbench,uvlm,openvla,pi05,gr00t,gr00t15,usim}. (ii) \emph{Harness baselines}: the frozen foundation model used directly (Raw) versus the same model with the hand-designed initial harness. (iii) \emph{Self-evolution baselines}: under the same foundation model, tools, \evolver, data, and compute budget, we compare experience-memory-based Reflexion~\cite{reflexion}, experience-summarization-based ExpeL~\cite{expel}, code-search-based ADAS~\cite{adas}, random gated edits, and \method without the verification gate. These settings evaluate how harness design, self-evolution strategy, and the verification mechanism affect performance.

\paragraph{Implementation Details.}
\label{sec:method:impl}
We use Claude~\opus~\cite{claudeopus55} as \evolver and use five foundation models as actors: \sonnet, \flash, \gpro, and the open-weight Qwen3.5-9B~\cite{qwen359} and Qwen3.8-27B~\cite{qwen38}. Each actor is evolved independently under the same setting for six generations, and \evolver revises its own program every three generations. All actors remain frozen throughout: evolution edits only the harness, and the same scorers, data splits, gate thresholds, and budgets are shared by every actor and every baseline. Results are averaged over evolution seeds.

\subsection{Main Results (RQ1)}
\label{sec:exp:main}

\paragraph{Image and Video Understanding.}
As shown in \cref{tab:sota}, \method consistently improves different foundation models on underwater image and video understanding without updating model parameters. On the image understanding task, all models surpass the best published VQA result, and localization improves by up to 23.1 points in Acc@0.5 over the raw actor, while mIoU exceeds the best published model by 12.2 points. On the video understanding task, \method improves all three foundation models, and the best result surpasses the previous state of the art by 6.2 points. Notably, harness self-evolution alone, without underwater fine-tuning, achieves competitive gains.

\begin{figure*}[t]
\centering
\includegraphics[width=\linewidth]{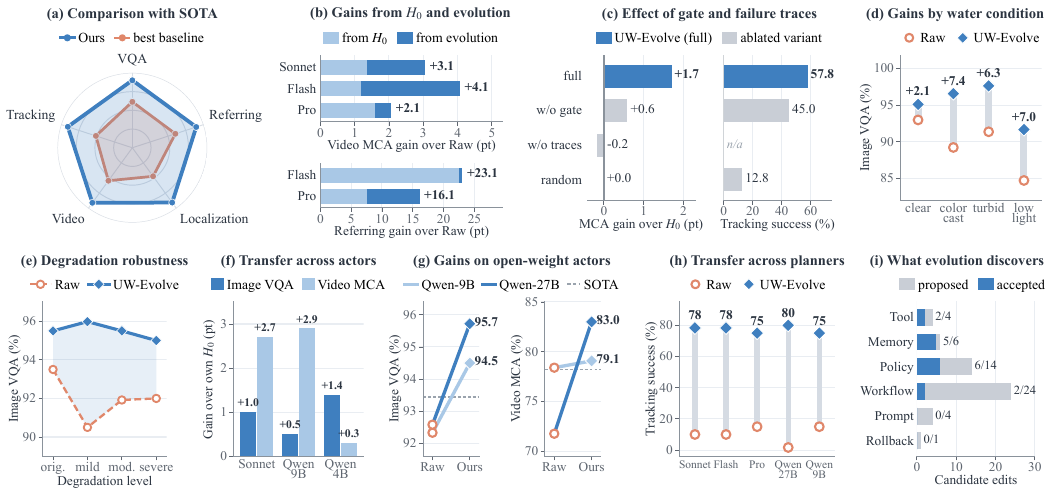}
 \caption{\textbf{Comprehensive analysis on the sealed test sets.} Raw denotes the foundation model without a harness, $H_0$ the initial hand-designed harness, and UW-Evolve the evolved harness. Dashed lines indicate the best published results. (a) Comparison with state-of-the-art methods across five task metrics. (b) Contributions of the initial harness and self-evolution to image and video understanding. (c) Ablation of the verification gate and failure traces. (d) VQA performance under different underwater conditions. (e) Robustness to increasing visual degradation. (f) Cross-model transfer of evolved harnesses. (g) Performance gains on small open-weight models. (h) Closed-loop control transfer across planners. (i) Distribution of proposed and accepted harness edits across component types.}

\label{fig:analysisrow}
\end{figure*}

\paragraph{Closed-Loop Control.}
As shown in \cref{tab:sota}(c), \method effectively reduces collisions in navigation and, on the more challenging dynamic tracking task, improves the success rate by 47.8 points on average and by up to 68.3 points. The evolved harness outperforms the hand-designed workflow and reduces token cost by about 83\%. As shown in \cref{fig:analysisrow}(h), it also transfers directly to other planners, all without model training.

\paragraph{Comparison with Self-Evolution.}
As shown in \cref{tab:main}, \method outperforms all other self-evolution procedures on T2, exceeding the strongest baseline by 0.5 and 0.8 points for the two foundation models. On the more challenging T3, it improves the mean success rate by 21.7 points over the best baseline and by 12.8 points over the variant without the verification gate. This indicates that \method helps more on complex tasks and that the verification gate improves the reliability of self-evolution.

\paragraph{Qualitative Results.} As shown in \cref{fig:examples}, \method yields clear improvements across all three tasks. In image understanding, the evolved harness improves the accuracy of object localization and scene recognition. In video understanding, a refined motion-reasoning strategy improves the understanding of dynamic events. In closed-loop control, a concise control rule achieves stable target tracking. These examples show that \method learns from failures to improve perception, reasoning, and control.

\subsection{Ablation and Analysis (RQ2)}
\label{sec:exp:ablation}

\paragraph{Harness versus Evolution.}
As shown in \cref{fig:analysisrow}(b), we assess the contribution of each component by comparing the raw foundation model without a harness (Raw), the hand-written initial harness ($H_0$), and \method. The initial harness substantially improves image and video understanding, and self-evolution adds consistent gains on top of it, improving Acc@0.5 and MCA by up to 8.6 and 2.9 points, respectively. Moreover, the token cost remains nearly unchanged before and after evolution, indicating that the gains stem from a better harness strategy rather than extra inference computation.

\paragraph{Gate and Failure Traces.}
As shown in \cref{fig:analysisrow}(c), removing the verification gate reduces the T2 gain by 1.1 points and the T3 success rate by 12.8 points, showing that statistical verification effectively filters for high-quality updates. Moreover, neither random edits nor candidate updates proposed without failure traces yield clear gains. Removing the recursive layer does not reduce accuracy, and a revised \evolver program was adopted in only 2 of 18 meta-trials, so the benefit of recursion remains inconclusive at this scale. Effective harness self-evolution therefore relies not only on reliable verification of updates but also on targeted improvements derived from past failures.

\paragraph{Robustness to Degradation.}
As shown in \cref{fig:analysisrow}(d), \method improves VQA accuracy by 7.4, 6.3, and 7.0 points under strong color cast, turbid water, and low light, respectively, versus 2.1 points on clear images, a larger advantage in harder conditions. As shown in \cref{fig:analysisrow}(e), when attenuation and backscatter are further strengthened, the raw model degrades noticeably, whereas \method stays within 1 point without re-evolution.

\subsection{Transfer and Discoveries (RQ3, RQ4)}
\label{sec:exp:transfer}

\paragraph{Cross-Model Generalization.}
As shown in \cref{fig:analysisrow}(f), evolved harnesses transfer effectively across foundation models without modification, with some transferred harnesses even outperforming those evolved specifically for the target models. This suggests that the learned strategies are general rather than model-specific.

\paragraph{Lightweight Model Adaptation.}
\method also improves small open-weight models, achieving gains of up to 3.2 VQA and 11.2 MCA points, as shown in \cref{fig:analysisrow}(g). Closed-loop control success rates further reach up to 80\%, as reported in \cref{fig:analysisrow}(h). These results make harness self-evolution practical for lightweight models and on-board deployment on underwater robots.

\paragraph{Failure-Driven Harness Evolution.}
\label{sec:exp:analysis}
As shown in \cref{fig:analysisrow}(i), \evolver analyzes past failures to identify weaknesses in the current harness and improve its tools, memory, policies, and workflows. Across all experiments, 150 candidate edits are proposed, of which 40 pass verification, with tool and memory edits achieving higher acceptance rates than workflow edits. The verification mechanism filters out ineffective edits and those that exploit the scorer to obtain artificially higher scores. Furthermore, the evolved harness learns practical task strategies. For example, when predicting animal movement, it distinguishes camera motion from the animal's own movement to reduce prediction errors. Overall, \method turns past failures into reliable, verified harness improvements.

\section{Conclusion}
\label{sec:conclusion}

We presented \method, an agent framework that adapts frozen foundation models to underwater image, video, and closed-loop tasks by evolving a single harness rather than model weights. \harness conditions its tools and rules on measured water statistics, and the failure-driven \evolver turns failures into readable code edits that must pass a paired statistical gate. Experiments show consistent gains over foundation and fine-tuned underwater models, the strongest results among self-evolution methods, and transfer across model families and sizes. Future work will extend the executor skills and validate verified evolution on real vehicles in open water.
\par

\section*{LLM Usage Statement}
We used Claude for coding assistance and ChatGPT for language polishing suggestions during manuscript preparation. The authors take full responsibility for all code, experiments, analyses, and scientific claims in this paper.

\end{document}